%% file: sigconf.tex
\pdfoutput=1
\documentclass[sigconf]{acmart}

\newtheorem{proposition}{Proposition}

\usepackage{placeins}
\usepackage{multirow}

\usepackage{algorithm}
\usepackage{algpseudocode}
\algrenewcommand\algorithmicrequire{\textbf{Input:}}
\algrenewcommand\algorithmicensure{\textbf{Output:}}
\algnewcommand\algorithmicparameter{\textbf{Parameter:}}
\algnewcommand\Parameter{\item[\algorithmicparameter]}

\AtBeginDocument{%
  }

\graphicspath{{figures/}}

\copyrightyear{2027}
\acmYear{2027}
\setcopyright{cc}
\setcctype{by}
\acmConference[KDD '27]{Proceedings of the 33rd ACM SIGKDD Conference on Knowledge Discovery and Data Mining V.1}{August 01--05, 2027}{San Jose, CA, USA}
\acmBooktitle{Proceedings of the 33rd ACM SIGKDD Conference on Knowledge Discovery and Data Mining V.1 (KDD '27), August 01--05, 2027, San Jose, CA, USA}
\acmDOI{10.1145/3862868.3871310}
\acmISBN{979-8-4007-3134-1/2027/08}

\begin{document}
	

\title{Discretize First, Propagate Later: Revisiting Text-Free Multi-Domain Graph Foundation Models}

\author{Xiang Chen}
\affiliation[obeypunctuation=true]{%
	\department{School of Information Science and Engineering},
	\department{Yunnan Key Laboratory of Intelligent Systems and Computing}\\
	\institution{Yunnan University}\\
	\city{Kunming}, \country{China}
}
\email{chenx@stu.ynu.edu.cn}

\author{Zhiwen Tang}
\affiliation[obeypunctuation=true]{%
	\department{School of Information Science and Engineering},
	\department{Yunnan Key Laboratory of Intelligent Systems and Computing}\\
	\institution{Yunnan University}\\
	\city{Kunming}, \country{China}
}
\email{zhiwen.tang@ynu.edu.cn}

\author{Jiahui Wang}
\affiliation[obeypunctuation=true]{%
	\department{School of Information Science and Engineering},
	\department{Yunnan Key Laboratory of Intelligent Systems and Computing}\\
	\institution{Yunnan University}\\
	\city{Kunming}, \country{China}
}
\email{wjh@ynu.edu.cn}

\author{Hao Peng}
\affiliation{%
	\department{School of Cyber Science and Technology}
	\institution{Beihang University}
	\city{Beijing}
	\country{China}
}
\email{penghao@buaa.edu.cn}

\author{Kun Yue}
\authornote{Corresponding author.}
\affiliation[obeypunctuation=true]{%
	\department{School of Information Science and Engineering},
	\department{Yunnan Key Laboratory of Intelligent Systems and Computing}\\
	\institution{Yunnan University}\\
	\city{Kunming}, \country{China}
}
\email{kyue@ynu.edu.cn}

\renewcommand{\shortauthors}{Xiang Chen, Zhiwen Tang, Jiahui Wang, Hao Peng, \& Kun Yue}

\begin{abstract}

Multi-domain graph pre-training is essential for developing graph foundation models (GFMs) capable of cross-domain generalization. Previous works primarily focus on designing adaptation strategies to mitigate distribution shifts across graph domains, but overlook the sensitivity of feature transformation layers in the shared graph neural network (GNN) encoder to inconsistent coordinate semantics, as well as the generalization potential of graph propagation. To investigate these issues, we revisit the standard text-free GFM pipeline of feature alignment, graph encoding, and pre-training objectives. We find that ({\romannumeral 1}) feature dimensional alignment alone cannot guarantee consistent coordinate semantics across domains; ({\romannumeral 2}) a neighboring subgraph discrimination objective can induce two-hop structural affinity without encoder-side propagation; and ({\romannumeral 3}) removing propagation layers during source pre-training improves transfer performance. Motivated by these insights, we propose DISPEL, a GFM based on the \textit{\textbf{Dis}cretize First, \textbf{P}ropagat\textbf{e} \textbf{L}ater} strategy. Specifically, DISPEL maps continuous multi-domain graph features into discrete tokens via vector quantization to establish a unified binary interface across diverse domains, and defers GNN propagation to downstream target-graph adaptation without explicit message passing during pre-training. Theoretical analysis shows that this asymmetric encoder design effectively controls the propagation of source graph structural perturbations, thereby tightening the target-domain risk bound. Extensive experiments demonstrate that DISPEL consistently outperforms state-of-the-art GFM baselines across diverse few-shot tasks with favorable scalability.
The code is available at \url{https://github.com/chenx-hi/DISPEL/}.

\end{abstract}


\maketitle

\input{sections/intro_new}
\input{sections/related_work}
\input{sections/analysis_new}

\input{sections/method_new}

\input{sections/theory}
\input{sections/experiments}
\input{sections/conclusion}

\begin{acks}
This work was supported by the Key Program of the National Natural Science Joint Foundation of China (No. U23A20298), the National Natural Science Foundation of China (Nos. 62666075, 62661062), the Program of Yunnan Key Laboratory of Intelligent Systems and Computing (No. 202549CE340006), and the Young Talent Program of Yunnan Province (No. C619300A197).
\end{acks}

\bibliographystyle{ACM-Reference-Format}
\bibliography{references}

\appendix

\input{sections/appendix}
\end{document}

%% file: sections/intro_new.tex
\section{Introduction}
\label{sec:introduction}

Foundation models have become a central paradigm in artificial intelligence, demonstrating strong generalization and adaptation capabilities across downstream tasks in natural language processing~\cite{nlp-fm} and computer vision~\cite{foundation-model}. Their success has motivated the development of graph foundation models~(GFMs), which seek to learn reusable knowledge from graph-structured data and transfer it across domains and tasks~\cite{gfm,gfm-survey}. A prevailing approach pre-trains a shared graph encoder on large-scale graphs from multiple source domains and subsequently adapts the resulting model to previously unseen target graphs, providing a general foundation for diverse graph learning problems~\cite{graphglue,mdgmix,zhu-gfm1}.

Given the substantial heterogeneity of graphs across domains in node attributes, structural patterns, and task formulations, a pivotal challenge in developing GFMs is addressing cross-domain distribution shifts~\cite{gfm}. LLM-based methods leverage the powerful language modeling capabilities of large language models to mitigate cross-domain attribute discrepancies via textual descriptions~\cite{graver,sa2gfm}. However, many real-world graphs lack explicit textual attributes. Text-free methods instead employ specialized adaptation mechanisms, such as prompt tokens and structure learning, to align features across domains~\cite{mdgpt,uniprompt,mdgfm}. The aligned features and graph structures are then fed into a shared graph neural network (GNN) encoder~\cite{gcn}, which is pre-trained using topology-aware proxy objectives such as subgraph discrimination~\cite{samgpt,bridge,r-gfm}. While these methods broaden the applicability of GFMs to non-textual graphs, pre-training a shared GNN encoder on heterogeneous source graphs leaves a fundamental question insufficiently understood:
\begin{center}
    \textit{What transferable knowledge is actually contributed by feature alignment, graph propagation, and structural supervision?}
\end{center}

\begin{figure}[t!]
	\centering
	\includegraphics[width=0.8\linewidth]{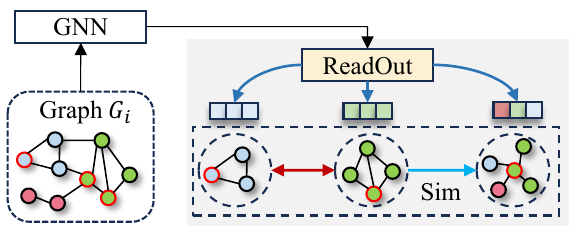}
	\Description{A source graph feeds a GNN. ReadOut then produces one
		vector for each of three ego-subgraphs by combining a marked center
		node with its neighbors. Similarity comparisons connect the anchor
		subgraph to a positive neighbor and a contrasting subgraph.}
    \caption{Illustration of topology-aware subgraph discrimination, where the ReadOut operation naturally incorporates neighborhood information by aggregating each center node with its local ego-subgraph context.}
\label{fig:pre_loss}
\end{figure}

We investigate this question by revisiting the standard text-free GFM pipeline from both the feature and structural perspectives. On the feature side, existing methods commonly apply graph-specific dimensionality reduction and subsequently use domain prompts or semantic adaptation modules to align the resulting representations~\cite{samgpt,mdgfm,bridge}. However, equal feature dimensionality does not imply a compatible coordinate system. Since projection spaces are independently constructed for different graphs, the same coordinate may represent unrelated attribute factors across domains. A shared encoder must consequently process heterogeneous semantics through the same parameters, limiting its ability to learn transferable feature transformations~\cite{all-in}. On the structural side, source topology affects pre-training through two distinct pathways. It is embedded into node representations through GNN message passing, while simultaneously serving as supervision through objectives constructed from neighboring subgraphs~\cite{graphprompt,mdgpt}, as illustrated in Fig.~\ref{fig:pre_loss}. Coupling these pathways makes it difficult to determine whether transferable structural knowledge originates from the shared encoder, the topology-aware objective, or their synergistic interaction.


Through controlled analyses of the feature interface and the placement of graph propagation, we obtain three findings that point to a unified design principle. First, a unified, task-agnostic discrete coordinate system is more promising as a shared cross-domain feature interface than independently constructed continuous projection spaces. Second, neighboring-subgraph discrimination can induce two-hop structural affinity even when the encoder performs no message passing, indicating that source topology can provide effective structural supervision without being embedded into feature transformation layers. Third, source-side propagation and target-side propagation play asymmetric roles in cross-domain transfer: removing propagation from the source encoder improves transferability, while explicit propagation over the target graph remains important for exploiting its authentic topology. Collectively, these findings suggest that the tight coupling among feature alignment, structural supervision, and graph propagation may be unnecessary.


Motivated by these findings, we propose the \textit{\textbf{Dis}cretize First, \textbf{P}ropagat\textbf{e} \textbf{L}ater} principle and instantiate it in a new text-free GFM framework named DISPEL. DISPEL first maps continuous features from different source graphs into compositional multi-hot tokens using a shared tokenizer and codebook. The resulting binary coordinates constitute a common discrete interface whose identities are shared across domains rather than inherited from independently constructed projection axes. Based on this interface, DISPEL pre-trains a node-wise encoder without learnable message passing, while retaining source-graph structure through neighboring-subgraph discrimination. During downstream adaptation, DISPEL uses the frozen pre-trained encoder to obtain initial target-node representations, and then propagates them over the actual target topology. This asymmetric design separates transferable feature transformation from domain-specific topology utilization.


In summary, our main contributions are as follows:
\begin{itemize}
	\item We revisit text-free GFMs, revealing the coordinate-wise semantic inconsistency as well as the unnecessary coupling between structural supervision and graph propagation.

	\item We propose DISPEL, a novel text-free GFM framework that follows the Discretize First, Propagate Later principle.
	
	\item We provide theoretical analysis demonstrating that subgraph discrimination can induce two-hop structural affinity, and that DISPEL achieves a tighter target risk bound.
	
	\item We conduct extensive experiments on diverse few-shot graph analysis tasks, demonstrating the effectiveness, transferability, and scalability of DISPEL.
\end{itemize}




%% file: sections/related_work.tex
\section{Related Work}
\label{sec:related-work}


\subsection{Graph Foundation Models}

Existing GFMs generally follow a two-stage paradigm of multi-domain graph pre-training and cross-domain adaptation.

\textbf{Graph pre-training} focuses on distilling transferable knowledge from massive unlabeled graphs to support diverse downstream tasks~\cite{zhu-gfm1,gfm}. Unlike supervised methods that require extensive labeled data~\cite{gcn,gat}, graph pre-training typically uses self-supervised objectives to capture structural and semantic patterns~\cite{gfm-survey}. Given the semantic heterogeneity across domains, existing methods are generally categorized into text-enhanced and text-free paradigms to align graph features. ({\romannumeral 1})~\textit{Text-enhanced} methods use language models to map graph attributes from different domains into a shared semantic space~\cite{ofa,gofa,graver}. However, their applicability depends on the availability of informative textual attributes. ({\romannumeral 2})~\textit{Text-free} methods directly integrate multi-domain knowledge from numerical features and graph structures through adaptation mechanisms such as learnable prompt modules~\cite{gcope,mdgpt,samgpt,mdgfm} and Riemannian geometry~\cite{riemanngfm,graphglue,r-gfm}. Although these methods apply to a broader range of graphs with non-textual attributes, they must simultaneously address feature and structural heterogeneity.

\textbf{Cross-domain adaptation} aligns pre-trained source knowledge with the target domain and can be categorized into graph fine-tuning and graph prompt learning. ({\romannumeral 1})~\textit{Graph fine-tuning} uses limited target-domain labels to update all or a subset of the pre-trained parameters~\cite{dgi,graphecl,dkgccl}. While effective, it often incurs substantial optimization overhead and severe overfitting risks under pronounced domain shifts or label scarcity~\cite{se-fsnc}. ({\romannumeral 2})~\textit{Graph prompt learning} introduces lightweight learnable prompts to modulate input or output representations while keeping the pre-trained weights frozen~\cite{gppt,all-in-one,pronog}. This paradigm facilitates cross-domain alignment and improves downstream performance, particularly in label-scarce settings~\cite{uniprompt,bridge,mdgmix}. In contrast, rather than explicitly resolving discrepancies between the source and target domains, we reveal the inherent ability of GNNs to generalize to novel domains and propose a simple yet effective method for cross-domain adaptation.

\subsection{Discrete Representation Learning on Graphs}

Vector quantization techniques offers a compact discrete representation for graph data by mapping continuous latent representations to a finite codebook~\cite{vq-vae}. Existing methods typically quantize node representations either during message passing or following structural encoding~\cite{vq-gnn,vq-graph}, while hierarchical or residual quantization has been explored to enhance representational capacity and encoding efficiency~\cite{hqa-gae,node-id}. Recent work further organizes discrete codes into transferable structural vocabularies to reuse structural knowledge shared across tasks~\cite{gft,cau-vq}. Departing from these methods, we forgo the pursuit of a universal structural vocabulary. Instead, we position discrete codes as a cross-domain feature interface prior to graph structural encoding, thereby facilitating the construction of multi-domain graph foundation models.


%% file: sections/analysis_new.tex
\section{Problem Setup and Empirical Motivation}
\label{sec:problem}



\subsection{Problem Formulation}
\label{sec:problem_formulation}

\textbf{Notations.}
An attributed graph is denoted by
$G=(\mathcal{V},\mathcal{E},\mathbf{X})$, where
$\mathcal{V}={v_1,v_2,\ldots,v_{|\mathcal{V}|}}$ is the node set,
$\mathcal{E}\subseteq\mathcal{V}\times\mathcal{V}$ is the edge set, and
$\mathbf{X}\in\mathbb{R}^{|\mathcal{V}|\times h}$ is the node feature matrix.
We use
$\mathbf{A}\in\mathbb{R}^{|\mathcal{V}|\times|\mathcal{V}|}$
to denote the adjacency matrix of $G$, and
$\mathcal{N}_G(v)$ to denote the one-hop neighborhood of node $v$.

\textbf{Multi-domain pre-training.}
Consider a collection of $M$ source graphs
$\mathcal{G}_S={G_1,G_2,\ldots,G_M}$, where each
$G_i=(\mathcal{V}_i,\mathbf{A}_i,\mathbf{X}_i)\in\mathcal{G}_S$
belongs to a source domain $D_i\in\mathcal{D}_S$.
The source graphs may differ substantially in feature dimensions, attribute distributions, structural patterns, and downstream tasks.
To learn transferable knowledge from these graphs, 
a typical text-free multi-domain graph pre-training framework consists of a feature aligner $FA(\cdot)$, a shared GNN encoder $f(\cdot)$, and a training objective $\mathcal{L}_{\mathrm{pre}}$~\cite{uniprompt, samgpt, bridge}.

First, the feature aligner $FA(\cdot)$ projects the node features of each source graph $G_i \in \mathcal{G}_S$ into a unified embedding space, $\tilde{\mathbf{X}}_i=FA(\mathbf{X}_i) \in\mathbb{R}^{|\mathcal{V}_i|\times d_h}$. Typically, $FA(\cdot)$ combines a dimensional aligner (\textit{e.g.}, PCA or SVD) with a prompt module to achieve dimensional and semantic alignment. Second, the aligned features and graph topology are fed into the shared GNN encoder $f(\cdot)$, which typically follows a message-passing paradigm to learn node representations by recursively aggregating information from neighboring nodes within each domain~\cite{gcn}, yielding $\mathbf{H}_i=f(\mathbf{A}_i,\tilde{\mathbf{X}}_i)$. Finally, a universal task template based on subgraph similarity discrimination is employed as the pre-training objective $\mathcal{L}_{\mathrm{pre}}$, thereby casting classification and link prediction into a unified formulation~\cite{graphprompt}.
\begin{equation}\label{equ:loss_pre}
		\mathcal{L}_{\mathrm{pre}} = -\sum_{G_i \in \mathcal{G}_S}  \sum_{v\in \mathcal{V}_i}\ln\frac{\exp(sim(\tilde{\mathbf{H}}_{i,v}, \tilde{\mathbf{H}}_{i,v^+})/\tau)}{\sum_{ (j,u) \in \mathcal{B}}\exp(sim(\tilde{\mathbf{H}}_{i,v}, \tilde{\mathbf{H}}_{j,u})/\tau)},
\end{equation}
where $\mathcal{B}$ denotes the set of candidate nodes in the same mini-batch, $\widetilde{\mathbf{H}}_{i,v}$ is the readout representation of the ego-graph centered at $v$, $v^{+}$ is a positive neighbor of $v$, $\tau$ is the temperature parameter. 

\textbf{Few-shot downstream adaptation.} Given an unseen target graph $G_t=(\mathcal{V}_t,\mathbf{A}_t,\mathbf{X}_t)$ from a target domain $D_t\in\mathcal{D}_T$, we assume that only $m$ labeled instances per class are provided as the support set $\mathcal{S}_t$, while the remaining instances form the query set $\mathcal{Q}_t$. The pre-trained encoder is typically frozen, and the feature aligner $FA(\cdot)$ is fine-tuned jointly with a task-specific predictor on $\mathcal{S}_t$. The adapted model is then used to classify the query instances in $\mathcal{Q}_t$.

\subsection{Vector Quantization} 

VQ techniques~\cite{gray1984vector} aim to represent a large set of continuous vectors $\mathbf{Z}=\{\mathbf{z}_1, \mathbf{z}_2, \cdots, \mathbf{z}_N \}$ with a compact codebook $\mathcal{C}=\{\mathbf{e}_1, \mathbf{e}_2, \cdots, \mathbf{e}_K\}$, where $N\gg K$. The codebook is often created using algorithms such as k-means clustering via optimizing the following objective:
\begin{equation}
	\min_{\mathcal{C}}
	\sum\nolimits_{i=1}^{N}
	\min_{1\leq k\leq K}
	\left\|\mathbf{z}_i-\mathbf{e}_k\right\|_2^2.
\end{equation}

Once the codebook is learned, each vector $\mathbf{z}_i$ can be approximated by its closest code vector $\mathbf{e}_{t} \in \mathcal{C}$, where $t=\arg\min_{k} \|\mathbf{z}_i-\mathbf{e}_k\|_2^2$. Unlike classical VQ techniques that select a single nearest codeword, we use a multi-hot binary assignment to compose code vectors.

\begin{figure}[t!]
	\centering
	\includegraphics[width=0.49\columnwidth]{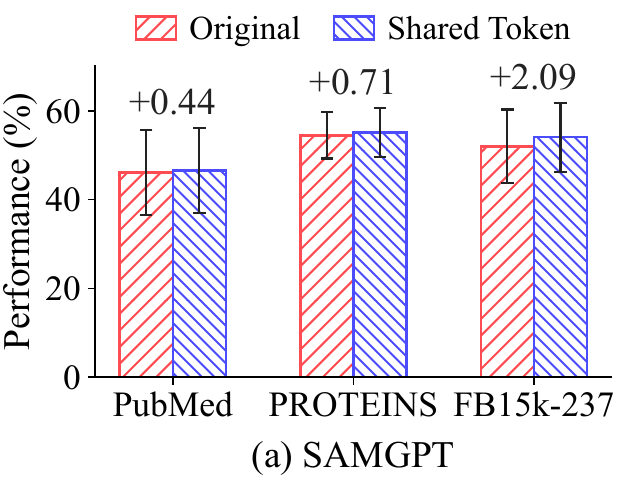}
	\hfill
	\includegraphics[width=0.49\columnwidth]{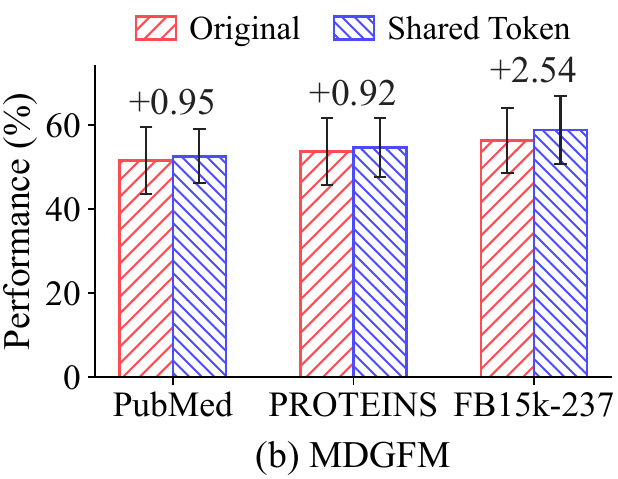}
	\Description{Two grouped bar charts with error bars compare original
		domain prompts and shared tokens. On PubMed, PROTEINS, and FB15k-237,
		shared tokens improve SAMGPT by 0.44, 0.71, and 2.09 percentage points
		and MDGFM by 0.95, 0.92, and 2.54 points, in dataset order.}
	\caption{Performance comparison between original domain prompts and our shared-token interface.}
	\label{fig:obs1}
\end{figure}

\subsection{ Empirical Motivation}

\textbf{Observation 1: Shared representation coordinate system can serve as a task-agnostic feature interface.}~Existing text-free GFMs typically use PCA or SVD to unify feature dimensions before employing domain prompts~\cite{mdgfm,bridge} or semantic alignment modules~\cite{uniprompt, graver,sa2gfm} to calibrate domain-specific features. However, matched dimensionality does not guarantee coordinate compatibility~\cite{all-in}. When domain-specific projections are constructed independently, the same coordinate need not serve a consistent representational role across domains. For example, the first projected dimension may primarily capture paper topics in a citation network, whereas the same dimension may encode atom types or electronegativity in a molecular graph. In such scenarios, despite the aligned feature dimensionality, the shared encoder processes fundamentally mismatched semantics using a single set of parameters.

This observation raises the question of whether heterogeneous graph features should be exposed to the shared encoder through a unified, task-agnostic coordinate interface, rather than through domain-specific continuous coordinates. To validate this hypothesis, we replace the domain prompt module in SAMGPT\cite{samgpt} and MDGFM~\cite{mdgfm} with a shared binary coordinate interface detailed later, leaving the remainder of the pipeline intact. As illustrated in Fig.~\ref{fig:obs1}, this substitution yields improved downstream transfer performance. This observation suggests that \textit{a shared encoder can interpret diverse inputs through a universal feature interface, obviating the reliance on domain-specific coordinate semantics}.

\begin{table}[t!]
	\centering
	\caption{Controlled study of graph propagation placement for few-shot node classification on PubMed.}
	\label{tab:propagation_placement}
	\resizebox{\columnwidth}{!}{
		\begin{tabular}{llccc}
			\toprule
			\multirow{2}{*}{Method}
			& \multirow{2}{*}{\shortstack{Source\\Propagation}}
			& \multicolumn{3}{c}{Target Adaptation} \\
			\cmidrule(lr){3-5}
			& & None & Coupled & Decoupled \\
			\midrule
			\multirow{2}{*}{SAMGPT~\cite{samgpt}}
			& With    & 46.21$\pm$7.67 & 48.23$\pm$6.45 & \underline{51.33$\pm$7.92}  \\
			& Without & 41.09$\pm$6.96 & 50.14$\pm$7.53 & \textbf{51.70$\pm$8.04}\\
			\midrule
			\multirow{2}{*}{BRIDGE~\cite{bridge}}
			& With    & 48.18$\pm$6.49 & \underline{53.37$\pm$6.39} & 52.08$\pm$5.36 \\
			& Without & 45.14$\pm$3.64 & 52.52$\pm$5.30 & \textbf{54.23$\pm$6.45} \\
			\midrule
			\multirow{2}{*}{MDGFM~\cite{mdgfm}}
			& With    & 47.08$\pm$5.22 & \underline{51.62$\pm$7.92} & 50.89$\pm$7.44 \\
			& Without & 45.46$\pm$7.65  & 49.77$\pm$5.86 & \textbf{51.84$\pm$7.35} \\
			\bottomrule
		\end{tabular}
	}
\end{table}

\textbf{Observation 2: Subgraph discrimination induces two-hop affinity without encoder-side graph propagation.}~As formulated in Eq.~\eqref{equ:loss_pre}, subgraph similarity discrimination constructs the ego-graph representations of two adjacent nodes as a positive pair. Given that the readout operation for each subgraph aggregates the center node and its one-hop context, the joint receptive field of a positive pair can extend to the two-hop neighborhood of the anchor node. This property suggests that the pre-training objective itself may induce two-hop structural affinity, reducing the need to embed learnable graph propagation into the shared encoder.

\begin{figure}[t!]
	\centering
	\includegraphics[width=0.49\columnwidth]{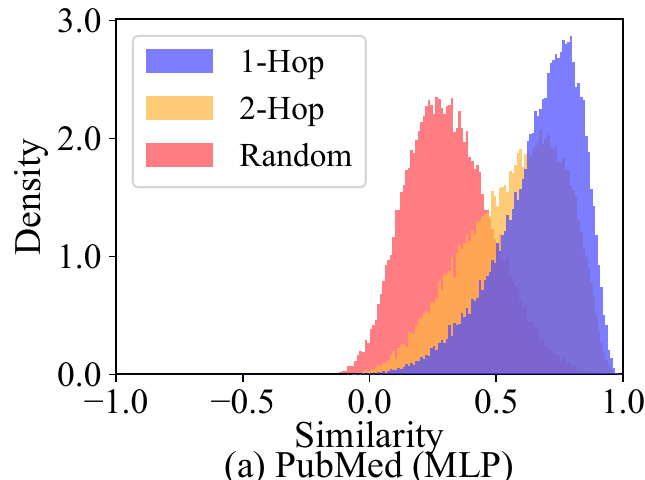}
	\hfill
	\includegraphics[width=0.49\columnwidth]{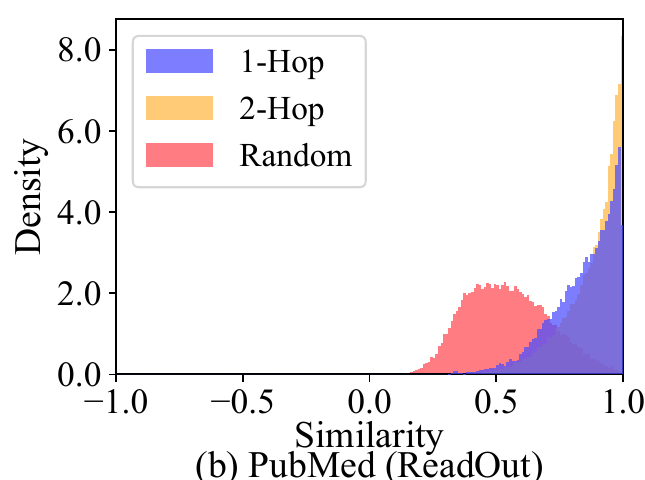}
	\Description{Two density plots on PubMed compare cosine similarities
		for one-hop, two-hop, and random node pairs. Neighbor pairs tend to
		be more similar than random pairs for both MLP outputs and subgraph
		readouts. After ReadOut, both neighbor groups concentrate near one.}
	\caption{Pairwise cosine similarity distributions of representations learned with neighboring-subgraph discrimination.}
	\label{fig:obs2}
\end{figure}

To investigate this hypothesis, we train a propagation-free node-wise MLP from scratch on PubMed under neighboring-subgraph discrimination. Fig.~\ref{fig:obs2} shows pairwise cosine similarity distributions between anchor nodes and their one-hop, two-hop, and random pairs. Using node-wise MLP outputs directly in Fig.~\ref{fig:obs2}(a), one-hop and two-hop pairs already exhibit a clear rightward margin over random pairs. With one-hop subgraph ReadOut in Fig.~\ref{fig:obs2}(b), this separation sharpens further as both neighbor types concentrate near unity. These findings suggest that \textit{subgraph discriminative supervision induces two-hop structural affinity without relying on graph propagation.}

\textbf{Observation 3: Structural propagation is more effective when deferred to the target graph.}
Although empirical observations suggest that subgraph discrimination preserves two-hop structural affinities within source graphs, the effects of graph propagation in source pre-training and target adaptation remain ambiguous. To investigate this issue, we consider pre-training both with and without graph propagation, and subsequently compare three strategies for downstream structural adaptation: ({\romannumeral 1}) Removing graph propagation entirely. ({\romannumeral 2}) Employing a standard GNN that couples feature transformation with graph propagation~\cite{gcn}. ({\romannumeral 3}) Adopting a decoupled architecture that executes an MLP-based feature transformation prior to stacking graph propagation layers on the target graph~\cite{dong2021equivalence,graphda}.

\begin{figure*}[ht!]
	\includegraphics[width=0.995\textwidth]{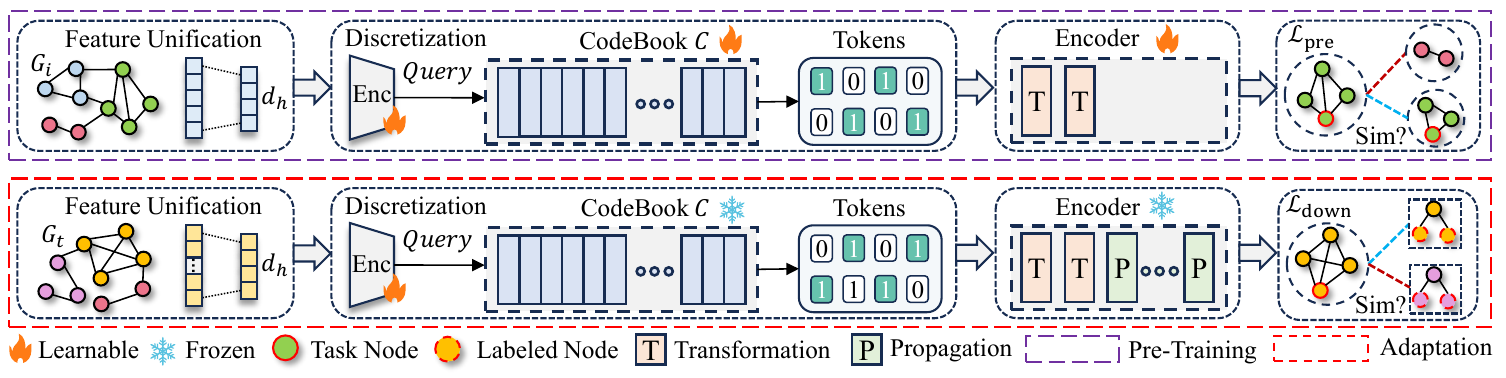}
	\Description{Two pipelines align graph features and discretize them
		into multi-hot tokens using a shared codebook. The top pipeline learns
		the tokenizer and codebook on source graphs, then trains a node-wise
		encoder by subgraph discrimination. In the bottom pipeline, a tuned
		target tokenizer uses the frozen codebook, and the frozen encoder's
		outputs propagate over the target graph before task prediction.}
	\caption{An Illustration of DISPEL Framework.}
	\label{fig:framework}
\end{figure*}

Empirical results in Table~\ref{tab:propagation_placement} demonstrate that completely removing graph propagation during downstream adaptation substantially degrades performance, indicating that the target graph structure remains a critical source of information for few-shot downstream adaptation. Meanwhile, a standard GNN does not necessarily yield the best performance. In contrast, the decoupled design achieves better results. These observations reveal the asymmetric role of graph propagation in cross-domain transfer: subgraph discriminative pre-training suffices to capture local structural affinities without embedding explicit propagation into the encoder, whereas \textit{downstream adaptation actively requires graph propagation over the authentic target topology to replenish structural information.}

%% file: sections/method_new.tex
\section{Methodology}
\label{sec:method}

\subsection{Framework Overview}
\label{sec:framework_overview}
The preceding empirical observations suggest that heterogeneous graph features can be unified through a shared discrete interface, while structural knowledge can be learned without rigidly encoding source-domain propagation patterns. Motivated by these insights, we propose DISPEL, a discretize first, propagate later GFM detailed in Fig.~\ref{fig:framework}. DISPEL first maps features from multiple domains into shared discrete codes, learns transferable knowledge through a subgraph discrimination task template, and deliberately defers graph propagation to the downstream adaptation stage.

\subsection{Shared Compositional Discrete Interface}
\label{sec:discrete_interface}

\textbf{Feature Unification.}~Graphs from diverse domains naturally exhibit different node feature dimensions. To address this discrepancy, we first center the raw features of each source graph and then project them into a unified dimension following prior work~\cite{graphglue}:
\begin{equation}
	\tilde{\mathbf{X}}_{i} =
	\operatorname{Proj}
	\left(
	\mathbf{X}_{i}
	-
	\mathbf{1}\boldsymbol{\mu}_{i}^{\top}
	\right)
	\in
	\mathbb{R}^{|\mathcal{V}_{i}|\times d_h},
	\quad
	 \text{For all $G_i \in \mathcal{G}_S$},
	\label{eq:feature-unification}
\end{equation}
where $d_h$ denotes the unified feature dimension, $\boldsymbol\mu_i$ is the mean node feature vector of graph $G_i$, and $\operatorname{Proj}(\cdot)$ denotes an SVD-based dimensionality reduction function.

\textbf{Feature Discretization.}~Observation 1 motivates us to consider that dimensional alignment alone
does not ensure coordinate compatibility, since coordinates independently derived from different graphs may encode fundamentally different semantics. To address this issue, we introduce a compositional tokenizer shared across all source graphs, rather than directly feeding these continuous projections into the shared encoder. The tokenizer converts the dimension-aligned continuous features into multi-hot tokens comprising $d_b$ task-agnostic binary coordinates, thereby establishing a unified and task-agnostic feature interface for the shared encoder:
\begin{equation}
	\operatorname{Token}_i(v)
	=
	\left(
	q_{i,v,1},
	q_{i,v,2},
	\ldots,
	q_{i,v,d_b}
	\right)
	\in
	\{0,1\}^{d_b},
	\quad
	v\in\mathcal{V}_i.
	\label{eq:multi-hot-token}
\end{equation}

Each binary coordinate corresponds to a distinct code vector within the shared codebook $\mathcal{C}$, dictating its participation in the node feature composition. Unlike conventional VQ, which assigns a single nearest codeword at a time, DISPEL activates exactly $k$ coordinates for each node and composes their code vectors into a discrete representation, where $1\leq k<d_b$ is a fixed token cardinality. For each node, the tokenizer encoder first parameterizes the activation propensities of all binary coordinates as:
\begin{equation}
	\mathbf{p}_{i,v}
	=
	\operatorname{Sigmoid}\left(
	\operatorname{Enc}\left(\tilde{\mathbf{x}}_{i,v}\right)
	\right)
	\in (0,1)^{d_b},
	\label{eq:token-probability}
\end{equation}
where $\operatorname{Enc}(\cdot)$ denotes the tokenizer encoder implemented as a two-layer MLP, and $p_{i,v,r}$ denotes the $r$-th entry of $\mathbf p_{i,v}$, representing the activation propensity of the corresponding code vector for node $v$. We select the $k$ coordinates with the largest values and denote their index set by $\mathcal S_{i,v}$.

We then construct the corresponding hard $k$-hot assignment and apply a straight-through estimator~\cite{ste} to propagate gradients through the relaxed scores:
\begin{equation}
	\begin{aligned}
		q_{i,v,r} =\operatorname{sg}\!\left(b_{i,v,r}-p_{i,v,r}\right)
		+p_{i,v,r}, \quad 
		b_{i,v,r}=\mathbb I\!\left[r\in\mathcal S_{i,v}\right]
	\end{aligned}
	\label{eq:straight-through-estimator}
\end{equation}
where $\operatorname{sg}(\cdot)$ is the stop-gradient operator. Accordingly, $q_{i,v,r}$ equals $b_{i,v,r}$ in the forward pass, while its gradient follows $p_{i,v,r}$ in the backward pass. During deterministic token export, we apply Top-$k$ selection directly to the activation propensities $\{p_{i,v,r}\}_{r=1}^{d_b}$, producing $\operatorname{Token}_i(v)$ with exactly $k$ active coordinates.

\textbf{Tokenizer Pre-training Objective.}~Given the straight-through $k$-hot token $\text{Token}_i(v)$ of node $v$ and a shared codebook $\mathcal{C}=\{\mathbf{e}_r\}_{r=1}^{d_b}$ comprising $d_b$ learnable code vectors, we combine the code vectors corresponding to the activated binary coordinates and define the latent representation of node $v$ as:
\begin{equation}
	\mathbf{z}_{i,v}
	=
	\frac{1}{\sqrt{k}}
	\sum\nolimits_{r=1}^{d_b}q_{i,v,r}\mathbf{e}_r.
	\label{eq:topk-code-composition}
\end{equation}

We then reconstruct $\tilde{\mathbf{x}}_{i,v}$ from $\mathbf{z}_{i,v}$ to mitigate the information loss incurred by continuous feature discretization:
\begin{equation}
	\mathcal{L}_{\mathrm{rec}} 	=
	 \frac{1}{N_S d_h}
	 \sum\nolimits_{G_i \in \mathcal{G}_S}  \sum\nolimits_{v\in \mathcal{V}_i}
	\left\|
	\operatorname{Dec}(\mathbf z_{i,v})
	-
	\tilde{\mathbf x}_{i,v}
	\right\|_2^2.
	\label{eq:tokenizer-reconstruction}
\end{equation}
where $\operatorname{Dec}(\cdot)$ denotes the tokenizer decoder implemented as a two-layer MLP, $N_S=\sum_{G_i\in\mathcal G_S}|\mathcal V_i|$ is the total number of source nodes.

In addition to reconstruction, we introduce commitment and global bit-balance regularizers. The commitment term aligns the relaxed activations with their hard Top-$k$ assignments, and the bit-balance term prevents the tokenizer from repeatedly activating only a small subset of coordinates. Their formulations and the complete tokenizer objective are provided in Appendix~\ref{app:tokenizer-objective}.


\subsection{Graph Propagation-Decoupled Pre-training}

\textbf{Subgraph Encoding.}~The preceding two observations indicate that neighboring-subgraph discrimination preserves local structural information in the source graphs without encoder-side message passing, while propagation over the source and target graphs need not be coupled within a single GNN. Motivated by these insights, we decouple transferable feature transformation from domain-specific graph propagation and train an encoder $f(\cdot)$ shared across graphs using the discretized source graph features $\operatorname{Token}_i(v)$. 

Specifically, we first freeze the shared tokenizer and derive deterministic discrete features $\text{Token}_i(v)$ for all source nodes. Then, we employ a two-layer MLP as $f(\cdot)$ to transform $\text{Token}_i(v)$ in a node-wise manner:
\begin{equation}
	\mathbf{H}_{i,v}
	=
	\mathbf{W}_2
	\operatorname{ReLU}
	\left(
	\mathbf{W}_1\operatorname{Token}_i(v)
	+
	\mathbf{b}_1
	\right)
	+
	\mathbf{b}_2 \in \mathbb{R}^{1\times d} ,
	\label{eq:node-encoding}
\end{equation}
where $\{\mathbf W_1,\mathbf W_2,\mathbf b_1,\mathbf b_2\}\subset\theta$ denote the learnable parameters of $f(\cdot)$, and $d$ is the dimension of the node representations. 

To preserve the distinct roles of the central node and its neighborhood context within the subgraph, we construct the subgraph representation by concatenating the center-node representation with the mean representation of its one-hop neighbors, rather than indiscriminately mixing them through a single pooling operation:
\begin{equation}
	\tilde{\mathbf{H}}_{i,v}
	=
	\left[
	\mathbf{H}_{i,v}
	\;\middle\Vert\;
	\operatorname{ReadOut}
	\left(
	\left\{
	\mathbf{H}_{i,u}
	\,\middle|\,
	u\in\mathcal{N}_i(v)
	\right\}
	\right)
	\right].
	\label{eq:subgraph-encoding}
\end{equation}

The ReadOut operator supports various aggregation schemes, including mean pooling, sum pooling, and more advanced techniques~\cite{graphprompt}. In our implementation, we adopt mean pooling.

\textbf{Encoder Pre-training Objective.} After obtaining the subgraph representations $\tilde{\mathbf{H}}_{i,v}$, we pre-train the encoder $f(\cdot)$ using the subgraph discrimination objective defined in Eq.~\eqref{equ:loss_pre}. 

Algorithm~\ref{alg:dispel-pretraining} summarizes DISPEL's two-stage
multi-domain pre-training procedure.

\begin{algorithm}[t]
	\caption{Pre-training Procedure of DISPEL}
	\label{alg:dispel-pretraining}
	\begin{algorithmic}[1]
		\Require Source graphs $\mathcal{G}_S=\{G_1,G_2,\cdots,G_M\}$, unified dimension $d_h$, token width $d_b$ and cardinality $k$.
		\Ensure Trained tokenizer $(\operatorname{Enc}^{*},
		\operatorname{Dec}^{*},\mathcal C^{*})$ and encoder $f_{\theta^{*}}$
		\State Initialize $\operatorname{Enc}$, $\operatorname{Dec}$, and
		$\mathcal C=\{\mathbf e_r\}_{r=1}^{d_b}$
		\State $\tilde{\mathbf X}_i\gets$ Align feature dimensions for every $G_i\in\mathcal G_S$
		by Eq.~\eqref{eq:feature-unification}
		\Statex \textbf{// Stage 1: Tokenizer pre-training}
		\Repeat
		\State Sample a node mini-batch $\mathcal B$ from
		all source graphs
		\State Tokenize $\mathcal B$ with $\operatorname{Enc}$ via Eqs.~\eqref{eq:token-probability}--\eqref{eq:topk-code-composition}
		\State $\mathcal L_{\mathrm{tok}}\gets$ Compute tokenizer objective by
		Eq.~\eqref{eq:complete-tokenizer-objective}
		\State Update $\operatorname{Enc}$, $\operatorname{Dec}$, and
		$\mathcal C$ using $\nabla\mathcal L_{\mathrm{tok}}$
		\Until{convergence}
		\State Freeze the tokenizer and export $\operatorname{Token}_i(v)$ for
		all source nodes via deterministic Top-$k$
		\Statex \textbf{// Stage 2: Propagation-decoupled encoder pre-training}
		\State Initialize the encoder parameters $\theta$
		\Repeat
		\State Sample an anchor mini-batch $\mathcal B$ and select
		$v^{+}\in\mathcal N_i(v)$ for each $(i,v)\in\mathcal B$
		\State $\mathbf H_{i,u}\gets$ Transform discrete node features in a node-wise
		manner by Eq.~\eqref{eq:node-encoding}
		\State $\tilde{\mathbf H}_{i,u}\gets$ Combine the center-node representation
		with its one-hop neighborhood context by Eq.~\eqref{eq:subgraph-encoding}
		\State $\mathcal L_{\mathrm{pre}}\gets$ Compute the subgraph-discrimination
		objective by Eq.~\eqref{equ:loss_pre}
		\State Update $\theta$ using $\nabla_{\theta}\mathcal L_{\mathrm{pre}}$
		\Until{convergence}
		\State \Return $(\operatorname{Enc}^{*},\operatorname{Dec}^{*},
		\mathcal C^{*},f_{\theta^{*}})$
	\end{algorithmic}
\end{algorithm}

\subsection{Graph Propagation-Augmented Adaptation}

\textbf{Target Graph Encoding.}~Motivated by Observation~3, we defer graph propagation to the target graph while keeping the pre-trained encoder free of message passing.

We align target features with $\text{Proj}(\cdot)$ and adapt the tokenizer encoder for a few epochs on the node pool $\mathcal V_{\mathrm{tune}}$. This pool contains only nodes of the support graphs for graph classification and all target nodes for node and edge classification. After adaptation, the frozen tokenizer produces deterministic features $\text{Token}_t(v)$ for support and query encoding. The frozen pre-trained encoder $f(\cdot)$ then produces initial node representations $\mathbf H_t$ for propagation over the target topology:
\begin{equation}
	\mathbf H_t
	=
	\alpha\mathbf H_t
	+
	\frac{1}{L}
	\sum\nolimits_{l=1}^{L}
	(1-\alpha)\mathbf{\tilde{A}}_t^{l}\mathbf H_t
	,
	\label{eq:target-graph-propagation}
\end{equation}
where $\mathbf{\tilde{A}}_t$ denotes the symmetrically normalized target adjacency matrix, $L$ is the propagation depth, and $\alpha\in[0,1]$ balances the initial and propagated node representations.

\begin{algorithm}[t]
	\caption{Downstream Adaptation Procedure of DISPEL}
	\label{alg:dispel-adaptation}
	\begin{algorithmic}[1]
		\Require Target graph $G_t=(\mathcal V_t,\mathbf A_t,\mathbf X_t)$,
		support set $\mathcal S_t$, query set $ \mathcal Q_t$, 
		pre-trained tokenizer $(\operatorname{Enc}^{*},\operatorname{Dec}^{*},
		\mathcal C^{*})$, encoder $f_{\theta^{*}}$, propagation depth $L$,
		and balance coefficient $\alpha$.
		\Ensure Adapted $\operatorname{Enc}_t^{*}$, class prototypes
		$\{\bar{\mathbf H}_y^{*}\}_{y\in\mathcal Y}$, and predictions
		$\{\hat y_x\}_{x\in\mathcal Q_t}$
		\State $\tilde{\mathbf X}_t\gets$ Align the target feature dimension
		by the target-graph counterpart of Eq.~\eqref{eq:feature-unification}
		\State Initialize $\operatorname{Enc}_t\gets\operatorname{Enc}^{*}$
		\State Freeze $\operatorname{Dec}^{*}$, $\mathcal C^{*}$, and
		$f_{\theta^{*}}$
		\Statex \textbf{// Stage 1: Target tokenizer adaptation}
		\Repeat
		\State Sample a node mini-batch $\mathcal B$ from $\mathcal{S}_t$
		\State Tokenize $\mathcal B$ with $\operatorname{Enc}_t$ via Eqs.~\eqref{eq:token-probability}--\eqref{eq:topk-code-composition}
		\State $\mathcal L_{\mathrm{tok}}^{(t)}\gets$ Compute the target
		tokenizer objective by 
		Eq.~\eqref{eq:complete-tokenizer-objective}
		\State Update $\operatorname{Enc}_t$ using
		$\nabla\mathcal L_{\mathrm{tok}}^{(t)}$
		\Until{the prescribed adaptation epochs are completed}
		\State Freeze $\operatorname{Enc}_t$
		\State $\operatorname{Token}_t(v)\gets$ Export deterministic Top-$k$
		tokens for all $v\in\mathcal V_t$
		\Statex \textbf{// Stage 2: Target-topology propagation}
		\State $\mathbf H_t^{(0)}\gets$ Transform target tokens in a node-wise
		manner by Eq.~\eqref{eq:node-encoding}
		\State $\tilde{\mathbf A}_t\gets$ Symmetrically normalize the target
		adjacency matrix
		\State $\mathbf H_t\gets$ Propagate the initial representations over
		$G_t$ by Eq.~\eqref{eq:target-graph-propagation}
		\State $\tilde{\mathbf H}_x\gets$ Construct task-specific
		representations for all $x\in\mathcal S_t\cup\mathcal Q_t$ 
		\Statex \textbf{// Stage 3: Few-shot prototype adaptation}
		\State Initialize $\bar{\mathbf H}_y$ for every $y\in\mathcal Y$
		\Repeat
		\State Sample a labeled mini-batch $\mathcal B$ from
		$\mathcal S_t$
		\State $\mathcal L_{\mathrm{down}}\gets$ Compute the
		prototype-based adaptation objective on $\mathcal B$ by
		Eq.~\eqref{eq:dst}
		\State Update $\{\bar{\mathbf H}_y\}_{y\in\mathcal Y}$ using
		$\nabla\mathcal L_{\mathrm{down}}$
		\Until{convergence}
		\State $\hat y_x\gets$ Predict each $x\in\mathcal Q_t$ by prototype
		similarity in Eq.~\eqref{eq:dst}
		\State \Return $\operatorname{Enc}_t^{*}$,
		$\{\bar{\mathbf H}_y^{*}\}_{y\in\mathcal Y}$, and
		$\{\hat y_x\}_{x\in\mathcal Q_t}$
	\end{algorithmic}
\end{algorithm}

\textbf{Downstream Adaptation Objective.}~Consistent with the pre-training stage, we formulate downstream adaptation using a universal task template predicated on subgraph similarity, which accommodates various classification tasks. Specifically, given a labeled support set $\mathcal{S}_t = \{(x_1, y_1), (x_2, y_2), \dots, (x_m, y_m)\}$, where $x_i$ denotes a node, graph, or edge instance and $y_i \in \mathcal{Y}$ represents its corresponding label within the label space $\mathcal{Y}$, we reformulate the classification objective to maximize the similarity between the task-specific instance representation and the class prototypes $\bar{\mathbf{H}}_{y_i}$:
\begin{equation} \label{eq:dst}
	\mathcal{L}_{\mathrm{down}} = - \sum_{(x_i, y_i) \in \mathcal{S}_t}\ln \frac{\exp(sim(\tilde{\mathbf{H}}_{x_i}, \bar{\mathbf{H}}_{y_i})/\tau)}{ \sum_{y \in \mathcal{Y}} \exp(sim(\tilde{\mathbf{H}}_{x_i}, \bar{\mathbf{H}}_{y})/\tau) }
\end{equation}
where $\tilde{\mathbf{H}}_{x_i}$ is the instance representation derived via a task-specific readout, and $\bar{\mathbf{H}}_{y_i}$ is the learnable class prototype associated with $y_i$. We provide the task-specific readout operators in Appendix~\ref{app:task-specific-readouts}.

Algorithm~\ref{alg:dispel-adaptation} summarizes the three-stage downstream adaptation procedure of DISPEL.

%% file: sections/theory.tex
\section{Theoretical Analysis}
\label{sec:theory}


\subsection{Faithfulness and Stability of Tokenization}
\label{sec:theory-tokenizer}

Observation~1 motivates a shared discrete coordinate system that preserves cross-domain feature discrepancies without being overly sensitive to feature perturbations. We next characterize these two properties for the deterministic Top-$k$ tokenizer.

\begin{proposition}
	\label{prop:topk-token-stability}
	For any $v\in\mathcal V_i$ and $u\in\mathcal V_j$, suppose the decoder is $L_D$-Lipschitz and $L_D\|\mathbf E\|_2>0$. The faithfulness of the tokenizer is characterized by
	\begin{equation}
		d_{\mathrm{tok}}\big((i,v),(j,u)\big) \geq ([\Delta_{i,v;j,u}-e_{i,v}-e_{j,u}]_+^2 / 2L_D^2\|\mathbf E\|_2^2)
		\label{eq:token-faithfulness}
	\end{equation}
	where $\Delta_{i,v;j,u}=\|\tilde{\mathbf x}_{i,v}-\tilde{\mathbf x}_{j,u}\|_2$, $e_{i,v}=\|\operatorname{Dec}(\mathbf z_{i,v})-\tilde{\mathbf x}_{i,v}\|_2$, $[x]_+=\max\{x,0\}$, $\mathbf E$ stacks the code vectors, and $d_{\mathrm{tok}}\big((i,v),(j,u)\big)=1-\mathbf q_{i,v}^{\top}\mathbf q_{j,u}/k$. If the token score encoder is additionally $L_g$-Lipschitz from $\ell_2$ to $\ell_\infty$ and Top-$k$ uses fixed tie-breaking, its stability satisfies
	\begin{equation*}
		d_{\mathrm{tok}}\big((i,v),(j,u)\big)
		\leq
		\min\!\left\{
		\beta_{i,v}(2L_g\Delta_{i,v;j,u}),
		\beta_{j,u}(2L_g\Delta_{i,v;j,u})
		\right\},
		\label{eq:token-stability}
	\end{equation*}
	where $\beta_{i,v}(t)$ is the normalized mass of scores lying within $t$ of the Top-$k$ boundary.
\end{proposition}

Proposition~\ref{prop:topk-token-stability} establishes two fundamental properties of the shared discrete feature interface, ensuring that feature discrepancies exceeding the reconstruction error do not suffer arbitrary collapse in token space, whereas feature perturbations alter coordinates strictly near the Top-$k$ boundary. Since $i$ and $j$ may originate from distinct graph domains, these theoretical guarantees substantiate Observation 1 along with the shared tokenizer design of DISPEL, demonstrating that a single binary coordinate system preserves both informativeness and stability in cross-domain settings.

\subsection{Effectiveness of Subgraph Discrimination}
\label{sec:theory-subgraph}

Observation~2 suggests that subgraph discrimination objective $\mathcal L_{\mathrm{pre}}$ can preserve two-hop structural affinity even when the encoder lacks a graph propagation mechanism. Next, we quantify the affinity induced between normalized subgraph representations centered at distinct endpoints of length-2 walks.

\begin{proposition}
	\label{prop:two-hop-affinity}
	Let
	$\mathcal N_i^{(2)}(v)$ denote the set of two-hop neighbors of $v$.
	Minimizing the subgraph discrimination objective
	$\mathcal L_{\mathrm{pre}}^{(i)}$ approximately minimizes the alignment loss between two-hop neighbors:
	\begin{equation}
		\begin{aligned}
			\mathcal L_{\mathrm{2hop}}^{(i)}
			&:=
			\frac{1}{2|\mathcal V_i|}
			\sum_{v\in\mathcal V_i}
			\frac{1}{|\mathcal N_i^{(2)}(v)|}
			\sum_{w\in\mathcal N_i^{(2)}(v)}
			\left\|
			\widehat{\mathbf H}_{i,v}
			-
			\widehat{\mathbf H}_{i,w}
			\right\|_2^2
			\\
			&\leq
			\frac{
				4d_{\max,i}(d_{\max,i}-1)
			}{
				\min_{v\in\mathcal V_i}
				|\mathcal N_i^{(2)}(v)|
			}
			\bigg[
			2+
			\tau\log\!\bigg(
			\frac{
				\exp(\mathcal L_{\mathrm{pre}}^{(i)})-1
			}{
				|\mathcal V_i|-2
			}
			\bigg)
			\bigg].
		\end{aligned}
		\label{eq:two-hop-affinity-bound}
	\end{equation}
	where 
	$\widehat{\mathbf H}_{i,v}
	=\tilde{\mathbf H}_{i,v}/\|\tilde{\mathbf H}_{i,v}\|_2$
	denote the normalized subgraph representation and
	$d_{\max,i}=\max_{v\in\mathcal V_i}|\mathcal N_i(v)|$.
\end{proposition}

Proposition~\ref{prop:two-hop-affinity} demonstrates that minimizing the subgraph discrimination objective $\mathcal L_{\mathrm{pre}}$ tightens an explicit upper bound on the dissimilarity between two-hop subgraph representations, thereby theoretically justifying Observation~2.

\subsection{Effectiveness of Generalization}
\label{section-effective}
Let $\mathbb{P}(G_i)$ and $\mathbb{P}(G_t)$ denote the data distributions of the source graph $G_i$ and the target graph $G_t$, respectively. Under the covariate shift assumption, $\mathbb{P}(G_t)$ can be approximated within the convex hull of the source distributions $\{\mathbb{P}(G_i)\}_{i=1}^{M}$, i.e., $\mathbb{P}(G_t)\approx\sum_{i=1}^{M}\pi_i\mathbb{P}(G_i)$, where $\pi_i\geq0$ and $\sum_{i=1}^{M}\pi_i=1$~\cite{mdgfm}. Then, based on the graph domain adaptation error bound~\cite{you-domain}, the cross-domain generalization error can be quantified as follows.

\begin{proposition}
\label{prop:cross-domain-error}
    Suppose the encoder $f(\cdot)$ and the classifier $c(\cdot)$ are Lipschitz continuous with constants $K_f$ and $K_c$, respectively. Let $\mathcal{Q}=\{q: G \mapsto \mathcal{Y} |q=c \circ f \}$ denote the hypothesis space of bounded real-valued functions. With probability at least $1-\delta$ over all source graphs simultaneously, the target domain risk $\epsilon_t(q_t)$ satisfies,
	\begin{equation}
		\label{eq:domain-generalization-bound}
		\begin{aligned}
			\epsilon_t(q_t)
			\leq {}&
			\sum\nolimits_{i=1}^{M}\pi_i
			\left[
			\widehat{\epsilon}_i(q_i)
			+
			2K_fK_c
			d_W\!\left(
			\mathbb{P}(G_i),
			\mathbb{P}(G_t)
			\right)
			\right]
			\\
			&+
			\sum_{i=1}^{M}\pi_i
			\sqrt{
				\frac{4d}{|\mathcal V_i|}
				\log\!\left(
				\frac{e|\mathcal V_i|}{d}
				\right)
				+
				\frac{1}{|\mathcal V_i|}
				\log\!\left(\frac{M}{\delta}\right)
			}
			+
			\Delta_{\boldsymbol{\pi}},
		\end{aligned}
	\end{equation}
	where $\widehat{\epsilon}_i(q_i)$ is the empirical risk on $G_i$, $d_W(\cdot,\cdot)$ is the first Wasserstein distance between graph-instance distributions, and $\Delta_{\boldsymbol{\pi}}$ satisfies,
	\begin{equation}
		\label{eq:combined-error}
		\begin{aligned}
			\Delta_{\boldsymbol{\pi}}
			=
			\sum\nolimits_{i=1}^{M}\pi_i
			\min
			\Big\{
			\left|
			\epsilon_i(q_i)-\epsilon_i(q_t)
			\right|,
			\left|
			\epsilon_t(q_i)-\epsilon_t(q_t)
			\right|
			\Big\}.
		\end{aligned}
	\end{equation}
\end{proposition}

Proposition~\ref{prop:cross-domain-error} indicates that tightening the target domain risk bound depends on minimizing the empirical source risk $\hat{\epsilon}_{i}(q_{i})$ and the domain discrepancy term $2K_fK_cd_W(\mathbb{P}(G_i), \mathbb{P}(G_t))$. The former can be optimized via the pre-training objective $\mathcal{L}_{\mathrm{pre}}$~\cite{bridge}, whereas the latter requires us to regularize the Lipschitz constant $K_f$~\cite{graphda}.

\begin{proposition}
	\label{prop:standard-gnn-lipschitz}
	Under the non-expansive normalization assumption on graph
	propagation and layerwise representations,
	the Lipschitz constant of the $L$-layer GNN satisfies
	$K_f\leq\sum\nolimits_{j=1}^{L}
	\prod\nolimits_{r=j}^{L}K_r$,
	where $K_r$ is the Lipschitz constant of the feature
	transformation at layer $r$.
\end{proposition}

The bound in Proposition~\ref{prop:standard-gnn-lipschitz} reflects the layer-wise accumulation  induced by repeatedly embedding graph propagation operations into encoder layers. Next, we examine the Lipschitz certificate of the encoder $f'(\cdot)$ obtained by removing these propagation operations.

\begin{proposition}
	\label{prop:asymmetric-lipschitz-certificate}
	For a target graph satisfying
	$\|\tilde{\mathbf A}_t\|_{\mathrm{op}}\leq1$, the $k$-step target graph
	propagation $\tilde{\mathbf A}_t^k$, where $k\geq1$, does not enlarge the
	Lipschitz certificate of $f'(\cdot)$ with respect to feature
	perturbations. If $L\geq2$ and $K_l>0$
	for every $l$, then $K_{f'}
		\leq
		\prod\nolimits_{l=1}^{L}K_l
		\le
			\sum\nolimits_{j=1}^{L}
			\prod\nolimits_{r=j}^{L}K_r.$
\end{proposition}

Proposition~\ref{prop:asymmetric-lipschitz-certificate} demonstrates that removing encoder-side propagation yields a smaller Lipschitz certificate, whereas fixed target-side propagation does not increase it. This tightens the domain discrepancy term in Proposition~\ref{prop:cross-domain-error} and theoretically justifies Observation~3 from the perspective of cross-domain generalization.

%% file: sections/experiments.tex
\begin{table*}[h!]
	\centering
	\caption{Few-shot performance on diverse downstream tasks, reported as
	mean $\pm$ standard deviation over 10 independent runs. The highest result
	is \textbf{bolded}, and the runner-up is \underline{underlined}.}
	\label{tab:overall_performance}
	\scriptsize
	\setlength{\tabcolsep}{3.2pt}
	\renewcommand{\arraystretch}{1.08}
	\resizebox{\textwidth}{!}{%
	\begin{tabular}{@{}l*{10}{c}@{}}
		\toprule
		\multirow{3}{*}{\textbf{Model}}
		& \multicolumn{4}{c}{\textbf{Node Classification}}
		& \multicolumn{4}{c}{\textbf{Graph Classification}}
		& \multicolumn{2}{c}{\textbf{Link Classification}} \\
		\cmidrule(lr){2-5}\cmidrule(lr){6-9}\cmidrule(lr){10-11}
		& \multicolumn{2}{c}{PubMed}
		& \multicolumn{2}{c}{Reddit}
		& \multicolumn{2}{c}{PROTEINS}
		& \multicolumn{2}{c}{HIV}
		& \multicolumn{2}{c}{FB15k-237} \\
		\cmidrule(lr){2-3}\cmidrule(lr){4-5}
		\cmidrule(lr){6-7}\cmidrule(lr){8-9}\cmidrule(lr){10-11}
		& 1-shot & 5-shot
		& 1-shot & 5-shot
		& 1-shot & 5-shot
		& 1-shot & 5-shot
		& 1-shot & 5-shot \\
		\midrule
		GCN
		& 39.86$\pm$7.08 & 52.07$\pm$5.95
		& 49.32$\pm$3.55 & 65.29$\pm$2.71
		& 51.07$\pm$8.30 & 57.61$\pm$6.36
		& 52.07$\pm$6.88 & 53.94$\pm$5.16
		& 40.36$\pm$7.02 & 61.99$\pm$5.73 \\
		GIN
		& 41.33$\pm$6.69 & 54.69$\pm$4.93
		& 48.80$\pm$4.24 & 67.90$\pm$2.62
		& 53.81$\pm$7.93 & 58.41$\pm$5.92
		& 52.80$\pm$6.57 & 55.03$\pm$4.57
		& 51.83$\pm$6.69 & 71.20$\pm$4.95 \\
		NodeID
		& 44.51$\pm$4.70 & 62.88$\pm$4.72
		& 41.97$\pm$2.74 & 64.24$\pm$2.02
		& 53.91$\pm$5.56 & 66.31$\pm$4.43
		& 53.10$\pm$3.67 & 56.22$\pm$1.87
		& 53.59$\pm$6.91 & 70.58$\pm$6.83 \\
		\midrule
		DGI/InfoGraph
		& 46.50$\pm$8.34 & 63.83$\pm$4.19
		& 54.33$\pm$4.94 & 69.05$\pm$1.74
		& 51.55$\pm$8.01 & 58.23$\pm$6.71
		& 50.62$\pm$6.08 & 53.51$\pm$4.03
		& 52.44$\pm$8.69 & 65.29$\pm$6.56 \\
		GraphECL
		& 49.63$\pm$7.96 & 62.33$\pm$4.81
		& 54.98$\pm$4.42 & 71.87$\pm$2.13
		& 51.20$\pm$7.99 & 53.64$\pm$6.67
		& 51.42$\pm$3.37 & 53.58$\pm$4.55
		& 50.82$\pm$9.17 & 67.97$\pm$6.13 \\
		DKGCCL
		& 50.64$\pm$9.27 & 63.92$\pm$4.48
		& 57.03$\pm$4.22 & 74.68$\pm$1.65
		& 50.40$\pm$8.52 & 62.53$\pm$5.31
		& 52.86$\pm$5.29 & 55.12$\pm$5.16
		& 50.05$\pm$8.79 & 70.18$\pm$8.25 \\
		\midrule
		All-In-One
		& 46.83$\pm$5.91 & 62.92$\pm$8.45
		& 61.39$\pm$3.47 & 72.53$\pm$1.50
		& 50.14$\pm$4.29 & \underline{66.51$\pm$5.27}
		& 50.58$\pm$2.41 & 54.83$\pm$2.24
		& 45.15$\pm$8.53 & 64.44$\pm$6.75 \\
		GraphPrompt
		& 47.69$\pm$9.77 & 62.44$\pm$7.72
		& 63.25$\pm$4.64 & 75.50$\pm$2.45
		& 54.16$\pm$9.48 & 65.71$\pm$5.70
		& 51.17$\pm$3.36 & 54.35$\pm$3.52
		& 49.11$\pm$8.42 & 68.32$\pm$7.33 \\
		ProNoG
		& 51.74$\pm$9.38 & 64.08$\pm$5.70
		& 64.06$\pm$3.99 & 77.72$\pm$2.03
		& 55.11$\pm$7.97 & 65.56$\pm$5.87
		& \textbf{54.81$\pm$6.99} & 56.85$\pm$4.91
		& 51.97$\pm$7.22 & 68.59$\pm$6.61 \\
		\midrule
		GFT
		& 51.96$\pm$7.23 & 62.54$\pm$4.59
		& 58.14$\pm$3.77 & 63.09$\pm$3.38
		& 53.95$\pm$5.71 & 61.13$\pm$3.53
		& 54.31$\pm$3.65 & 56.34$\pm$2.51
		& 52.91$\pm$8.63 & 75.96$\pm$7.41 \\
		GCOPE
		& 52.63$\pm$7.46 & 61.92$\pm$5.58
		& 64.35$\pm$4.39 & 73.04$\pm$5.27
		& 54.07$\pm$5.73 & 62.83$\pm$3.97
		& 54.17$\pm$3.64 & 57.13$\pm$2.19
		& 52.63$\pm$8.57 & 77.96$\pm$6.47 \\
		SAMGPT
		& 48.23$\pm$6.45 & 56.62$\pm$6.10
		& 61.74$\pm$5.93 & 70.87$\pm$2.20
		& 54.46$\pm$5.21 & 62.46$\pm$4.36
		& 53.33$\pm$5.69 & 56.18$\pm$2.13
		& 51.98$\pm$8.32 & 76.86$\pm$7.35 \\
		BRIDGE
		& \underline{53.37$\pm$6.39} & \underline{65.13$\pm$6.57}
		& \underline{65.86$\pm$4.47} & 79.37$\pm$3.56
		& 55.26$\pm$7.23 & 62.75$\pm$6.17
		& \underline{54.71$\pm$4.26} & 56.16$\pm$3.42
		& 57.12$\pm$7.79 & 78.54$\pm$6.61 \\
		MDGFM
		& 51.62$\pm$7.92 & 64.54$\pm$3.66
		& 65.14$\pm$5.99 & 76.33$\pm$4.70
		& 53.73$\pm$7.91 & 59.73$\pm$6.10
		& 52.79$\pm$3.78 & 53.64$\pm$1.85
		& 56.28$\pm$7.68 & 76.30$\pm$6.06 \\
		GraphGLUE
		& 52.84$\pm$5.82 & 61.78$\pm$4.90
		& 63.85$\pm$4.71 & \underline{84.78$\pm$5.23}
		& \underline{56.07$\pm$4.34} & 60.68$\pm$3.61
		& 54.56$\pm$3.45 & \underline{57.76$\pm$3.14}
		& \underline{58.57$\pm$6.61} & \underline{82.31$\pm$5.46} \\
		R-GFM
		& 51.01$\pm$6.31 & 63.62$\pm$5.64
		& 56.87$\pm$3.52 & 75.11$\pm$2.13
		& 55.53$\pm$7.86 & 62.63$\pm$7.76
		& 49.88$\pm$3.80 & 54.17$\pm$2.02
		& 49.25$\pm$8.45 & 71.31$\pm$5.98 \\
		MDGMIX
		& 50.62$\pm$7.14 & 60.82$\pm$6.13
		& 60.91$\pm$3.73 & 76.08$\pm$2.67
		& 52.38$\pm$8.54 & 58.29$\pm$5.25
		& 51.57$\pm$8.00 & 53.19$\pm$3.13
		& 55.55$\pm$9.71 & 73.28$\pm$7.45 \\
		\midrule
		\textsc{DISPEL}
		& \textbf{55.45$\pm$6.21} & \textbf{67.78$\pm$3.71}
		& \textbf{73.39$\pm$5.22} & \textbf{87.93$\pm$1.80}
		& \textbf{59.31$\pm$8.33} & \textbf{73.05$\pm$4.68}
		& 54.49$\pm$3.03 & \textbf{58.19$\pm$2.96}
		& \textbf{65.90$\pm$8.51} & \textbf{86.89$\pm$4.06} \\
		\bottomrule
	\end{tabular}%
	}
\end{table*}

\section{Experiments}
\label{sec:experiments}


\subsection{Experimental Setups}
\label{sec:experimental_setups}

\textbf{Datasets.}~We use five representative benchmark datasets
spanning diverse domains and tasks: the academic citation network PubMed~\cite{cora-data}
and the social network Reddit~\cite{reddit-data} for node classification, the protein graph
dataset PROTEINS~\cite{protein-data} and the molecular graph dataset HIV~\cite{hiv-data} for graph classification,
and the knowledge graph FB15k-237~\cite{fb-data} for link classification.

\noindent\textbf{Baselines.}~We compare DISPEL with four categories of baselines:
\begin{itemize}
	\item \textit{Supervised GNNs.}
	GCN~\cite{gcn}, GIN~\cite{gin}, and NodeID~\cite{node-id}.
	\item \textit{Self-Supervised Pre-training.}
	DGI~\cite{dgi}, GraphECL~\cite{graphecl}, InfoGraph~\cite{infograph}, and DKGCCL~\cite{dkgccl}.

	\item \textit{Graph Prompt Fine-tuning.}
	All-In-One~\cite{all-in-one}, ProNoG~\cite{pronog}, and GraphPrompt~\cite{graphprompt}.

	\item \textit{Multi-Domain Graph Pre-training.}
	GFT~\cite{gft}, GCOPE~\cite{gcope}, SAMGPT~\cite{samgpt},
	BRIDGE~\cite{bridge}, MDGFM~\cite{mdgfm}, GraphGLUE~\cite{graphglue},
	R-GFM~\cite{r-gfm}, and MDGMIX~\cite{mdgmix}.
\end{itemize}

\noindent\textbf{Evaluation Protocol.} Multi-domain methods are pre-trained on four datasets and adapted to the remaining dataset, whereas single-domain baselines are trained and evaluated within each dataset. For $k$-shot adaptation ($k\in\{1,5\}$), we sample $k$ labeled instances per class and split the remaining target data into 10\% validation and 90\% test sets. We use accuracy for node and edge classification and AUC for graph classification. All reported results are averaged over 10 independent runs.
See Appendix~\ref{app:additional_experiments} for experimental details.

\begin{table*}[t]
	\centering
	\caption{Ablation performance (\%) with relative decreases ($\Delta$\%) on
	all five downstream datasets. FD and TP denote feature
	discretization and target-side propagation, respectively.}
	\label{tab:ablation}
	\scriptsize
	\setlength{\tabcolsep}{2.0pt}
	\renewcommand{\arraystretch}{1.08}
	\resizebox{\textwidth}{!}{%
	\begin{tabular}{@{}l*{20}{c}@{}}
		\toprule
		\textbf{Target}
		& \multicolumn{4}{c}{PubMed}
		& \multicolumn{4}{c}{Reddit}
		& \multicolumn{4}{c}{PROTEINS}
		& \multicolumn{4}{c}{HIV}
		& \multicolumn{4}{c}{FB15k-237} \\
		\cmidrule(lr){2-5}\cmidrule(lr){6-9}\cmidrule(lr){10-13}
		\cmidrule(lr){14-17}\cmidrule(lr){18-21}
		\textbf{Shot}
		& \multicolumn{2}{c}{1-shot} & \multicolumn{2}{c}{5-shot}
		& \multicolumn{2}{c}{1-shot} & \multicolumn{2}{c}{5-shot}
		& \multicolumn{2}{c}{1-shot} & \multicolumn{2}{c}{5-shot}
		& \multicolumn{2}{c}{1-shot} & \multicolumn{2}{c}{5-shot}
		& \multicolumn{2}{c}{1-shot} & \multicolumn{2}{c}{5-shot} \\
		\cmidrule(lr){2-3}\cmidrule(lr){4-5}
		\cmidrule(lr){6-7}\cmidrule(lr){8-9}
		\cmidrule(lr){10-11}\cmidrule(lr){12-13}
		\cmidrule(lr){14-15}\cmidrule(lr){16-17}
		\cmidrule(lr){18-19}\cmidrule(lr){20-21}
		\textbf{DISPEL}
		& 55.45 & $\Delta$ & 67.78 & $\Delta$
		& 73.39 & $\Delta$ & 87.93 & $\Delta$
		& 59.31 & $\Delta$ & 73.05 & $\Delta$
		& 54.49 & $\Delta$ & 58.19 & $\Delta$
		& 65.90 & $\Delta$ & 86.89 & $\Delta$ \\
		-\,(w/o FD)
		& 46.40 & \underline{16.33} & 54.64 & \underline{19.38}
		& 69.62 & \underline{5.14} & 83.97 & \underline{4.50}
		& 57.54 & \textbf{2.98} & 71.90 & \underline{1.57}
		& 53.99 & \underline{0.93} & 55.74 & \underline{4.21}
		& 52.64 & \textbf{20.13} & 77.68 & \underline{10.60} \\
		-\,(w/o TP)
		& 44.43 & \textbf{19.87} & 54.17 & \textbf{20.09}
		& 41.70 & \textbf{43.18} & 55.34 & \textbf{37.06}
		& 58.43 & \underline{1.48} & 71.33 & \textbf{2.36}
		& 53.62 & \textbf{1.60} & 54.75 & \textbf{5.92}
		& 57.26 & \underline{13.11} & 73.82 & \textbf{15.04} \\
		\bottomrule
	\end{tabular}%
	}
\end{table*}

\subsection{Experimental Results}
\label{sec:overall_performance}

\textbf{Exp-1: Generalization Evaluation.}~
We conduct comprehensive experiments across five datasets to evaluate the effectiveness of DISPEL in cross-domain few-shot settings against representative baselines. As shown in Table~\ref{tab:overall_performance}, the results demonstrate that:

({\romannumeral 1}) Overall, DISPEL achieves the best performance in nine out
of ten settings and improves over the strongest baseline in each setting by
3.72\% on average, demonstrating strong generalization.

({\romannumeral 2}) From the perspective of task granularity, DISPEL
outperforms the runners-up on Reddit 1-shot, PROTEINS 5-shot, and FB15k-237
1-shot by 7.53\%, 6.54\%, and 7.33\%, respectively, demonstrating
its effectiveness across node-, graph-, and link-level downstream tasks.

({\romannumeral 3}) In specific scenarios, single-domain methods outperform several multi-domain baselines, suggesting that multi-domain pre-training may introduce source-specific structural biases that impede transferability. This observation further justifies deferring graph propagation to the target-domain adaptation stage.

({\romannumeral 4}) Notably, DISPEL falls short of the best result by
only 0.32\% on HIV 1-shot, but regains the best performance
under the 5-shot setting. This suggests that extreme low-shot adaptation on
molecular graphs remains challenging, while DISPEL can rapidly benefit from
additional supervision.

\begin{figure}[t]
	\centering
	\includegraphics[width=0.44\textwidth]{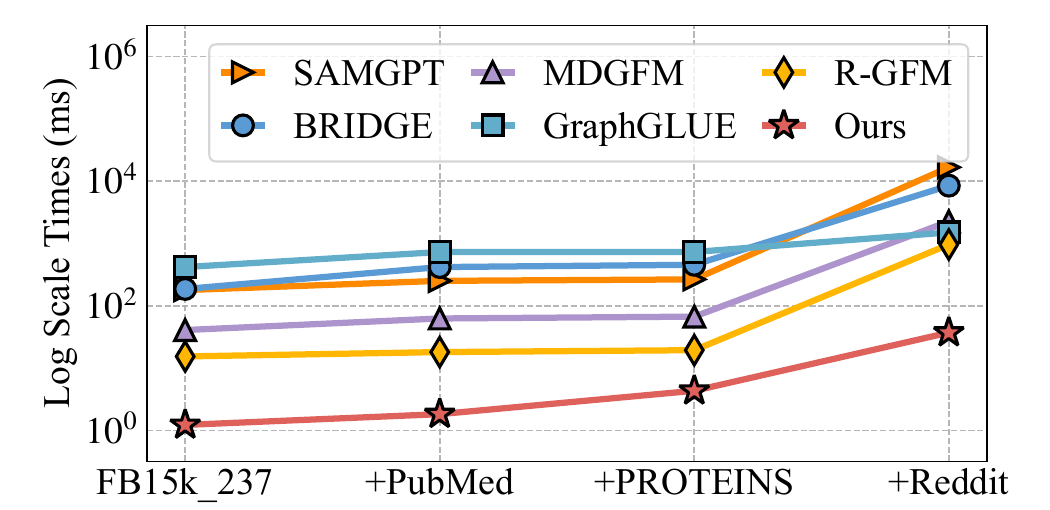}
	\Description{A log-scale line chart comparing the pre-training time of six
		methods as PubMed, PROTEINS, and Reddit are progressively added to
		FB15k-237. DISPEL has the lowest pre-training time in every setting.}
	\caption{Pre-training time of different methods as the pre-training data are
		progressively expanded.}
	\label{fig:scalability}
\end{figure}

\textbf{Exp-2: Scalability Evaluation.}~
We conduct scalability experiments to evaluate the computational efficiency of DISPEL by progressively expanding the pre-training data. Starting with FB15k-237, we sequentially incorporate PubMed, PROTEINS, and Reddit and compare the corresponding pre-training time. As shown in Fig.~\ref{fig:scalability}, the results demonstrate that:

({\romannumeral 1}) Across varying pre-training data scales, DISPEL
consistently achieves the lowest pre-training time. Compared with the most
efficient baseline, R-GFM, DISPEL delivers speedups of 5.31$\times$,
6.40$\times$, 3.07$\times$, and 25.94$\times$ in the four settings,
respectively, demonstrating a significant pre-training efficiency advantage.

({\romannumeral 2}) As PubMed, PROTEINS, and Reddit are sequentially
incorporated, the pre-training overhead increases for  all methods. Notably,
the baselines incur substantially higher costs after the large-scale Reddit
dataset is added. In contrast, DISPEL requires only approximately 6.19 minutes, whereas the fastest baseline, R-GFM, requires
approximately 2.68 hours, demonstrating that DISPEL can
efficiently scale to large-scale multi-domain pre-training.

\textbf{Exp-3: Ablation Study.}~
We conduct ablation experiments to evaluate the contributions of feature discretization and target-side propagation. As shown in Table~\ref{tab:ablation}, the results demonstrate that:

({\romannumeral 1}) Overall, removing feature discretization or target-side
propagation degrades performance across all ten settings, with average relative
decreases of 8.58\% and 15.97\%, respectively, validating the necessity of
both components.

({\romannumeral 2}) Removing feature discretization causes relative decreases
of 19.38\% and 20.13\% on PubMed 5-shot and FB15k-237 1-shot, respectively,
indicating that the discrete feature interface effectively mitigates
cross-domain feature discrepancies.

({\romannumeral 3}) Removing target-side propagation leads to decreases of 19.87\% and 20.09\% on PubMed 1-shot and 5-shot, respectively, and
15.04\% on FB15k-237 5-shot, demonstrating the importance of propagating over
the target topology for downstream adaptation.

\begin{figure}[t]
	\centering
	\includegraphics[width=0.478\textwidth]{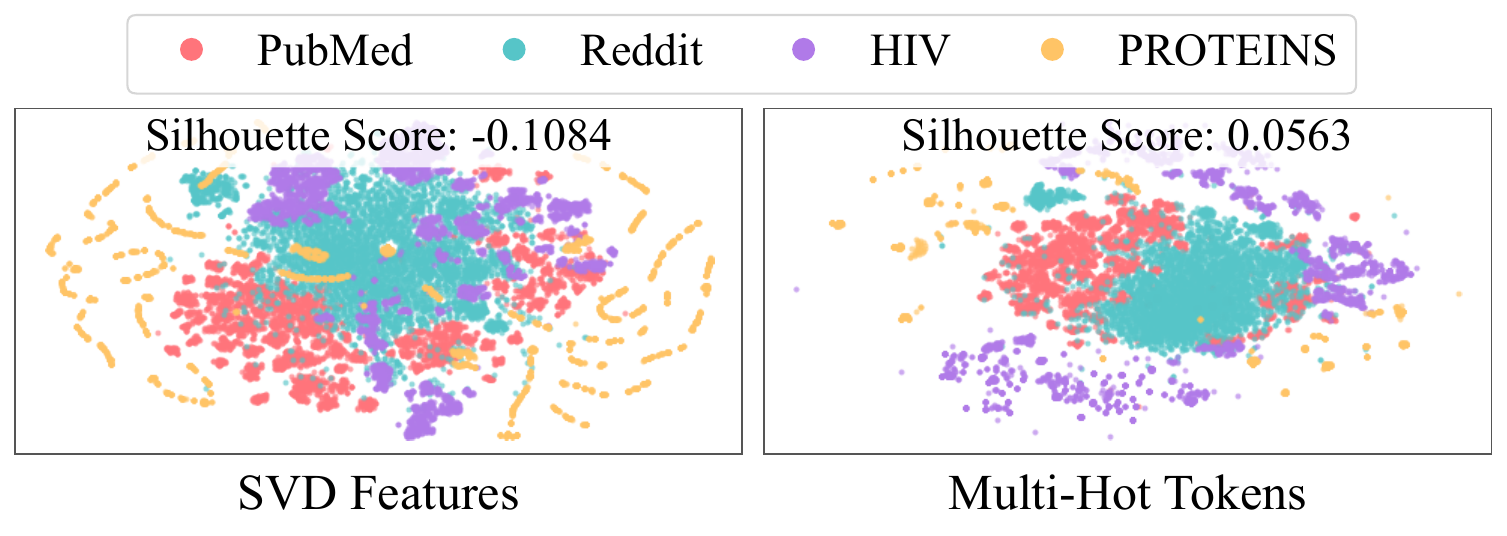}
	\par\smallskip
	\includegraphics[width=0.478\textwidth]{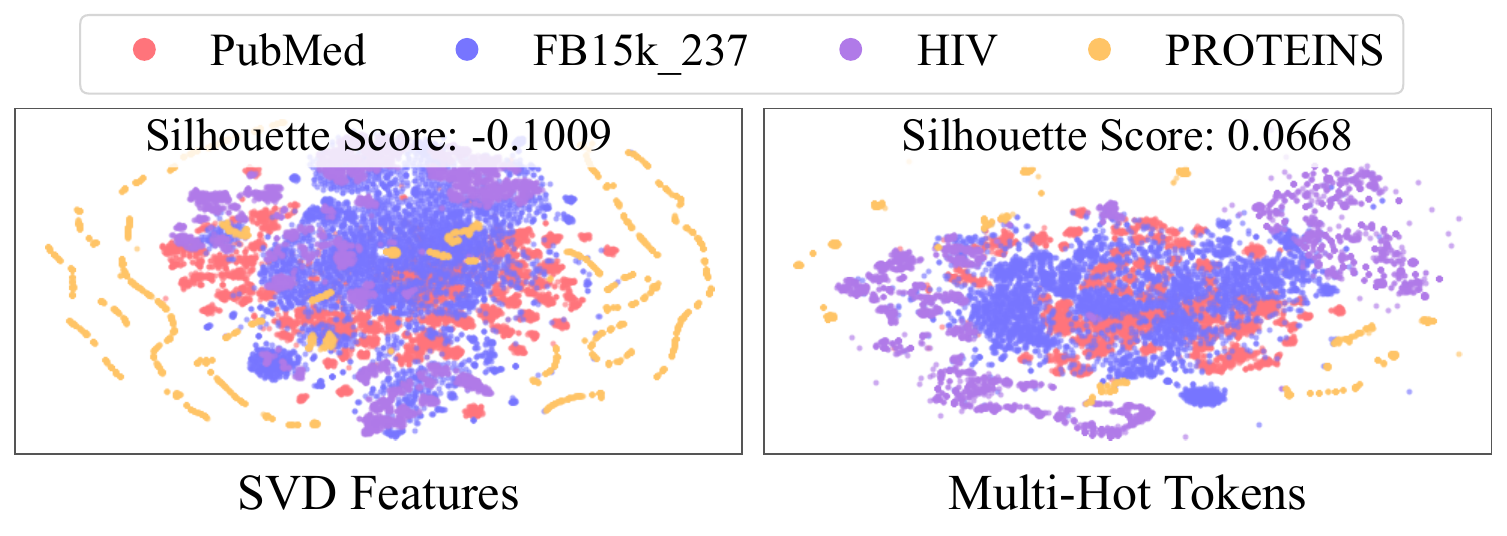}
	\Description{Four t-SNE scatterplots compare SVD features on the left
		with multi-hot tokens on the right. Points are colored by graph domain.
		With FB15k-237 held out in the top row, the Silhouette Score rises from
		minus 0.1084 to 0.0563. With Reddit held out in the bottom row, it rises
		from minus 0.1009 to 0.0668. Domain clusters become clearer and still
		overlap substantially.}
	\caption{t-SNE visualizations of SVD features and Multi-Hot tokens under two pre-training domain combinations.}
	\label{fig:feature_space_visualization}
\end{figure}

\textbf{Exp-4: Feature Space Visualization.}~
We employ t-SNE to visualize the continuous features mapped by SVD and the
Multi-Hot token representations produced by feature discretization, and use the
Silhouette Score based on domain labels to quantify how features from different
graph domains are organized. As shown in Fig.~\ref{fig:feature_space_visualization}, the
results demonstrate that:

({\romannumeral 1}) Overall, the SVD-mapped features are highly entangled
across graph domains. After feature discretization, the Silhouette Scores
increase from $-0.1084$ to $0.0563$ and from $-0.1009$ to $0.0668$,
indicating that features from the same domain form clearer clusters and
that different domains are better separated in the unified space.

({\romannumeral 2}) Substantial overlap remains across graph domains after
feature discretization, indicating that the unified token space allows
domains to share common attribute patterns while retaining feature
variations that are specific to individual graph domains.

%% file: sections/conclusion.tex
\section{Conclusion}
\label{sec:conclusion}

In this work, we revisit feature alignment, structural supervision, and graph
propagation in text-free multi-domain GFMs, and accordingly introduce the
\textit{Discretize First, Propagate Later} strategy for cross-domain graph
learning. Guided by this strategy, we propose DISPEL, which uses shared
compositional discrete representations to unify heterogeneous node features
and defers explicit graph propagation from source pre-training to target-domain
adaptation. Empirical results show that DISPEL outperforms state-of-the-art
baselines in most evaluated node-, graph-, and link-level few-shot tasks.
Theoretical analysis further shows that decoupling feature
transformations from domain-specific graph propagation effectively mitigates 
source-graph structural perturbations and tightens the target-domain risk
bound. Future work will examine the applicability of this strategy to more
complex graph structures, including heterogeneous and dynamic graphs, and
develop more flexible discrete representations and target-side propagation
mechanisms.

%% file: sections/appendix.tex
\input{appendix/method_details}

\input{appendix/experiments}

%% file: appendix/method_details.tex
\section{Additional Method Details}
\label{app:method-details}

\input{appendix/tokenizer_objective}
\input{appendix/task_specific_readout}
\input{appendix/algorithms}

%% file: appendix/tokenizer_objective.tex
\subsection{Tokenizer Regularization}
\label{app:tokenizer-objective}

This subsection provides the detailed tokenizer regularizers omitted from the
main text. Recall that $N_S=\sum_{G_i\in\mathcal{G}_S}|\mathcal{V}_i|$ is the
total number of source nodes, $d_b$ is the number of binary coordinates,
$p_{i,v,r}$ is the activation propensity, and $b_{i,v,r}$ is
its hard Top-$k$ assignment. Each hard token contains exactly $k$ active
coordinates.

The commitment regularizer aligns each relaxed activation with its hard
assignment while treating the latter as a fixed target:
\begin{equation}
	\mathcal{L}_{\mathrm{com}}
	=
	\frac{1}{N_S d_b}
	\sum\nolimits_{G_i\in\mathcal{G}_S}
	\sum\nolimits_{v\in\mathcal{V}_i}
	\sum\nolimits_{r=1}^{d_b}
	\left(
		p_{i,v,r}
		-
		\operatorname{sg}\!\left(b_{i,v,r}\right)
	\right)^2.
	\label{eq:tokenizer-commitment}
\end{equation}

To regulate aggregate bit usage, the global bit-balance regularizer matches
the empirical use of every binary coordinate to the usage rate $k/d_b$
implied by fixed-cardinality Top-$k$ selection:
\begin{equation}
	\mathcal{L}_{\mathrm{bal}}
	=
	\frac{1}{d_b}
	\sum\nolimits_{r=1}^{d_b}
	\left(
		\frac{1}{N_S}
		\sum\nolimits_{G_i\in\mathcal{G}_S}
		\sum\nolimits_{v\in\mathcal{V}_i}
		q_{i,v,r}
		-
		\frac{k}{d_b}
	\right)^2.
	\label{eq:tokenizer-balance}
\end{equation}
Because $q_{i,v,r}$ has the hard value $b_{i,v,r}$ in the forward pass,
this term balances the actual selected coordinates, while its gradient is
propagated through $p_{i,v,r}$ by the straight-through estimator. Moreover,
$\sum_{r=1}^{d_b}b_{i,v,r}=k$ holds identically for every node, so an
additional per-node sparsity or cardinality penalty would be constant and is
therefore unnecessary.

The complete tokenizer objective is
\begin{equation}
	\mathcal{L}_{\mathrm{tok}}
	=
	\lambda_{\mathrm{rec}}\mathcal{L}_{\mathrm{rec}}
	+
	\lambda_{\mathrm{com}}\mathcal{L}_{\mathrm{com}}
	+
	\lambda_{\mathrm{bal}}\mathcal{L}_{\mathrm{bal}},
	\label{eq:complete-tokenizer-objective}
\end{equation}
where the three $\lambda$ coefficients control the corresponding loss terms.
These objectives depend only on the dimension-aligned source features and do
not use source-graph adjacency or node labels. During optimization, the
full-data averages above are estimated using tokenizer mini-batches.

%% file: appendix/task_specific_readout.tex
\subsection{Task-Specific Readouts}
\label{app:task-specific-readouts}

Let $\mathbf h_v=\mathbf H_t[v,:]\in\mathbb R^d$ denote the propagated
representation of target node $v$ obtained from
Eq.~\eqref{eq:target-graph-propagation}. We construct the representation
$\tilde{\mathbf H}_x$ of a downstream instance $x$ according to its
prediction level.


\textbf{Node classification.} For a target node $v$ in the target graph $G_t$, we formulate its final representation by decoupling its ego-feature from its local neighborhood context. Specifically, we first derive the context vector $\mathbf{c}_v$ by performing mean-pooling over the representations of its one-hop neighbors:
\begin{equation}
    \begin{aligned}
        \mathbf c_v
        &=
        \begin{cases}
            \displaystyle
            \frac{1}{|\mathcal N_{G_t}(v)|}
            \sum\nolimits_{u\in\mathcal N_{G_t}(v)}\mathbf h_u,
            & |\mathcal N_{G_t}(v)|>0,\\[6pt]
            \mathbf 0,
            & |\mathcal N_{G_t}(v)|=0,
        \end{cases}
    \end{aligned}
    \label{eq:downstream-neighbor-context}
\end{equation}

where $\mathbf{h}_u \in \mathbb{R}^d$ denotes the encoded feature of node $u$, and zero-padding is applied for isolated nodes. Subsequently, the final node-level readout $\tilde{\mathbf{H}}_v$ is constructed by concatenating the center node's ego-feature $\mathbf{h}_v$ with its context vector $\mathbf{c}_v$:
\begin{equation}
	\tilde{\mathbf{H}}_v = \left[ \mathbf{h}_v  \Vert \mathbf{c}_v \right] \in \mathbb{R}^{2d}.
	\label{eq:downstream-node-readout}
\end{equation}

\textbf{Graph classification.} For a target graph $G$ with node set
$\mathcal V_G$, we directly apply mean--max pooling to its propagated node
representations:
\begin{equation}
    \tilde{\mathbf H}_G
    =
    \left[
        \frac{1}{|\mathcal V_G|}
        \sum\nolimits_{v\in\mathcal V_G}\mathbf h_v
        \,\middle\Vert\,
        \operatorname*{Max}_{v\in\mathcal V_G}\mathbf h_v
    \right]
    \in\mathbb R^{2d},
    \label{eq:downstream-graph-readout}
\end{equation}

where the maximum is taken element-wise. Unlike node classification, graph
classification does not apply an additional ego readout after propagation.

\textbf{Link classification.} For an ordered edge $(u,v)$, we concatenate
the endpoint readouts from Eq.~\eqref{eq:downstream-node-readout}, their
element-wise product, and their element-wise absolute difference:
\begin{equation}
    \tilde{\mathbf H}_{(u,v)}
    =
    \left[
        \tilde{\mathbf H}_u
        \,\middle\Vert\,
        \tilde{\mathbf H}_v
        \,\middle\Vert\,
        \tilde{\mathbf H}_u \odot \tilde{\mathbf H}_v
        \,\middle\Vert\,
        \left|\tilde{\mathbf H}_u-\tilde{\mathbf H}_v\right|
    \right]
    \in\mathbb R^{8d},
    \label{eq:downstream-edge-readout}
\end{equation}

For each downstream task, the learnable class prototype
$\bar{\mathbf H}_y$ has the same dimension as its corresponding instance
representation and is optimized on the support set through
Eq.~\eqref{eq:dst}.

%% file: appendix/algorithms.tex

\subsection{Complexity Analysis}
\label{app:complexity}

\begin{table*}[t]
	\centering
	\caption{Computational and memory complexity of the key modules in DISPEL.}
	\label{tab:dispel-complexity}
	\renewcommand{\arraystretch}{1.16}
	\begin{tabular*}{\textwidth}{@{\extracolsep{\fill}}lcc@{}}
		\toprule
		\textbf{Module}
		& \textbf{Computational complexity}
		& \textbf{Memory complexity} \\
		\midrule
		Compositional tokenizer
		& $\mathcal O\!\left(B\!\left[
		d_e(d_h+d_b+d_z)+d_bd_z+d_b+k\log k\right]\right)$
		& $\mathcal O\!\left(B(d_h+d_e+d_b+d_z)\right)$ \\
		Propagation-free encoder
		& $\mathcal O\!\left(Rd_f(d_b+d)\right)$
		& $\mathcal O\!\left(R(d_b+d_f+d)\right)$ \\
		In-batch subgraph discrimination
		& $\mathcal O\!\left(B^2d\right)$
		& $\mathcal O\!\left(B^2+Bd\right)$ \\
		Sparse target propagation
		& $\mathcal O\!\left(L(n_t+e_t)d\right)$
		& $\mathcal O\!\left(e_t+n_td\right)$ \\
		Prototype matching
		& $\mathcal O\!\left(SC_td_x\right)$
		& $\mathcal O\!\left((S+C_t)d_x+SC_t\right)$ \\
		\bottomrule
	\end{tabular*}
\end{table*}

Table~\ref{tab:dispel-complexity} lists the key costs, where $B$ and $R$ denote
the mini-batch size and the number of distinct nodes encoded in sampled
ego-graphs; $d_h$, $d_b$, $d_z$, and $d$ are the aligned-feature, token,
code-vector, and representation dimensions; and $d_e$ and $d_f$ are hidden
dimensions. For the target graph, $n_t=|\mathcal V_t|$ and
$e_t=|\mathcal E_t|$; $L$, $S$, $C_t$, and $d_x$ denote the propagation depth,
support-set size, number of classes, and task dimension. Memory excludes model
parameters.

Thus, the total computational cost per mini-batch in pre-training is
$\mathcal O\big(B[d_e(d_h+d_b+d_z)+d_bd_z+d_b+k\log k]
+Rd_f(d_b+d)+B^2d\big)$.
After the target tokens are obtained, adaptation costs
$\mathcal O\big(n_td_f(d_b+d)+L(n_t+e_t)d+SC_td_x\big)$.
For fixed model dimensions, batch size, and propagation depth, the
graph-dependent adaptation cost is linear in the size of the target graph.

%% file: appendix/experiments.tex
\begin{table*}[t]
	\centering
	\caption{Statistics of the five datasets used in our experiments. ``--'' indicates
		the absence of native node attributes. Following
		GraphGLUE~\cite{graphglue}, we use Node2Vec to obtain 64-dimensional node
		embeddings for FB15k-237 from its training graph.}
	\label{tab:dataset_statistics}
	\renewcommand{\arraystretch}{1.12}
	\setlength{\tabcolsep}{6pt}
	\begin{tabular}{@{}llcccccc@{}}
		\toprule
		\textbf{Domain} & \textbf{Dataset} & \textbf{Task}
		& \textbf{\#Graphs} & \textbf{Avg.\ \#Nodes} & \textbf{Avg.\ \#Edges}
		& \textbf{Feature Dim.} & \textbf{\#Classes} \\
		\midrule
		Citation Network & PubMed & Node cls. & 1 & 19,717 & 88,648 & 500 & 3 \\
		Social Network & Reddit & Node cls. & 1 & 232,965 & 114,615,892 & 602 & 41 \\
		Knowledge Graph & FB15k-237 & Link cls. & 1 & 14,541 & 310,116 & -- & 237 \\
		Bioinformatics & PROTEINS & Graph cls. & 1,113 & 39.1 & 145.6 & 3 & 2 \\
		Molecular & HIV & Graph cls. & 41,127 & 25.5 & 27.5 & 9 & 2 \\
		\bottomrule
	\end{tabular}
\end{table*}

\begin{figure*}[t]
	\centering
	\includegraphics[width=0.77\textwidth]{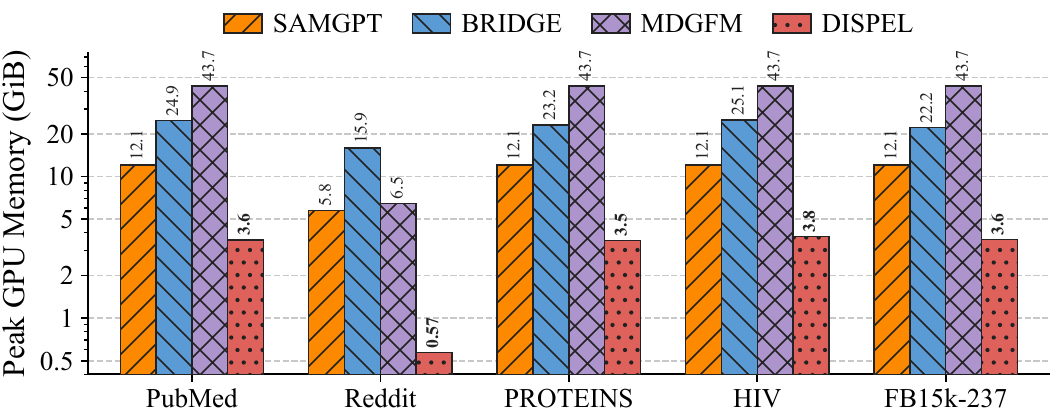}
	\Description{Grouped bar chart comparing the peak GPU memory consumption
		of SAMGPT, BRIDGE, MDGFM, and DISPEL under five leave-one-domain-out
		pre-training configurations. DISPEL uses the least memory in every
		configuration.}
	\caption{Peak pre-training GPU memory (GiB, log scale) across five
		leave-one-domain-out settings. The x-axis shows the held-out domain.
		DISPEL values measure peak allocation during Stage~2 encoder pre-training.}
	\label{fig:pretraining_memory}
\end{figure*}

\section{Experimental Details}
\label{app:additional_experiments}

\subsection{Datasets}
\label{app:datasets}

We provide detailed statistics of the five datasets in
Table~\ref{tab:dataset_statistics}. These datasets span five distinct domains
and three task levels, allowing us to evaluate cross-domain transfer under
substantial differences in graph scale, topology, and feature semantics.
Note that FB15k-237 contains 14,541 entities, 237 relation types, and
310,116 triples, with 272,115/17,535/20,466 triples for
training/validation/testing, respectively; given its 237 relations,
downstream adaptation follows a 10-way $k$-shot setting.

\subsection{Experimental Settings}
\label{app:experimental_settings}

\textbf{Implementation Details.}~We adopt official implementations for all baselines and follow the hyperparameter settings specified in their original papers. All experiments are conducted on a Linux server equipped with an AMD EPYC 9654 CPU (96 cores, 192 threads), 314 GiB of RAM, and dual NVIDIA RTX 6000 Ada Generation GPUs (48 GiB VRAM each).

For all methods, we use SVD to project the input
features to a unified dimension of 64. We set the mini-batch size to 256 and
adopt two-hop neighbor sampling with a fanout of 10 at each hop.
For DISPEL, the reconstruction, commitment, and balance coefficients of the
tokenizer are set to 1.0, 0.25, and 0.5, respectively. We set the token
dimension to 128 and activate the Top-$k$ coordinates with $k=48$. The
temperature is set to 0.15. Pre-training uses a learning rate of $0.001$. During target adaptation, the tokenizer is tuned for 10
epochs, the propagation depth is set to 10, and the learning rate and weight
decay are set to $0.005$ and $0.00005$, respectively.

\subsection{Pre-training Memory Consumption}
\label{app:pretraining_memory}

We conduct a leave-one-domain-out experiment to evaluate the memory
efficiency of DISPEL during multi-domain pre-training. We vary the
composition and size of the pre-training data by holding out one domain
and using the remaining four in each configuration. For DISPEL, we report
the peak allocated GPU memory during Stage~2 encoder pre-training.
As shown in Fig.~\ref{fig:pretraining_memory}, DISPEL records the lowest
peak in all five configurations, using 68.9\% to 90.1\% less memory than
SAMGPT, the lowest-memory baseline. These results suggest that deferring
message passing to downstream adaptation helps reduce the memory demand
of encoder pre-training, allowing DISPEL to scale to larger multi-domain
graph datasets.